%% file: main.tex
\pdfoutput=1
\documentclass[10pt,twocolumn,letterpaper]{article}

\usepackage{wacv}

\input{preamble}


\definecolor{wacvblue}{rgb}{0.21,0.49,0.74}
\usepackage[pagebackref,breaklinks,colorlinks,allcolors=wacvblue]{hyperref}

\def\confName{WACV}
\def\confYear{2027}

\title{PTPC: Prototype-Based Test-Time Prediction Calibration for Few-Shot Object Detection}

\author{Md Tanvir Hossain Saikat, Md Hasanul Kabir, Md Akib Haider\\
Islamic University of Technology, Bangladesh\\
{\tt\small \{tanvirhossain3, hasanul, akibhaider\}@iut-dhaka.edu}}

\hypersetup{
 pdftitle={PTPC: Prototype-Based Test-Time Prediction Calibration for Few-Shot Object Detection},
 pdfauthor={Md Tanvir Hossain Saikat, Md Hasanul Kabir, Md Akib Haider},
 pdfsubject={Few-shot object detection with fixed-output score rescoring},
 pdfkeywords={few-shot object detection, prototype rescoring, confidence calibration}
}

\begin{document}
	
	\maketitle
	
	\begin{abstract}
		Few-shot detectors can produce plausible post-NMS boxes
		whose confidence omits two relative cues: competition
		among novel classes and evidence that a base class better explains the region. We ask whether these omissions
		can be repaired through inference-time rescoring. We introduce Prototype-Based Test-Time Prediction Calibration (PTPC), which comprises two modules: a contextual novel-prototype rescorer, which
		pools frozen foundation-model patch tokens and compares
		the predicted label with all novel support prototypes, and
		an independently usable Base-Confusability Guard, which
		continuously attenuates scores according to excess base-
		versus-novel prototype evidence. We evaluate full PTPC on CNN-based detectors and apply the Guard independently to foundation-model detectors that provide compatible region features. On PASCAL VOC, PTPC improves mean novel AP50 over paired detector-only baselines by 11.8 points for DeFRCN and 5.6 points for MFDC; the corresponding gains on MS COCO are 2.4 and 2.5 AP points.
		For native FSOD-VFM, the Guard adds 1.91 VOC AP50 and 0.60 COCO AP and for No-Time-to-Train 1.58 VOC AP50/0.75 COCO AP on our paired No-Time reproduction.  Improvements hold across all 42 evaluated detector–shot settings. With all Guard parameters selected on the other benchmark and frozen, the standalone Guard also improves AP, AP50, ECE, and Brier score across all 38 evaluated settings for FSOD-VFM and our No-Time-to-Train reproduction. 
		Changing the encoder alone does not reproduce the full PTPC result;
		an absolute-similarity control stays at native AP50.
	\end{abstract}
	
	\section{Introduction}
	\label{sec:intro}
	
	Few-shot object detection (FSOD) adapts detectors to novel categories
	from few labeled examples. With few training examples for novel classes, a detector may confidently predict one class even when another class is a better match.
	As a result, some novel-class predictions become less reliable. And
	after non-maximum suppression, these scores determine detection ranking
	and threshold decisions.
	
	We study whether relative evidence can improve the ranking of these
	detections at inference time. By keeping boxes and
	labels fixed, we isolate the effect of confidence rescoring
	on detection performance. But it also introduces a limitation as score changes cannot recover missed objects, poor
	localization, or incorrect labels.
	
	DeFRCN's Prototypical Calibration Block (PCB)~\cite{defrcn} combines detector confidence with only the assigned-class prototype similarity using RoIAlign features from a pretrained CNN. This unary comparison omits competing novel and base classes.
	
	We introduce Prototype-Based Test-Time Prediction Calibration (PTPC), with two modules (Fig.~\ref{fig:pipeline}). The \emph{contextual novel-prototype} module pools full-image patch tokens from a frozen foundation encoder within each box, retaining contextual information. It compares the pooled descriptor with all novel support prototypes and fuses the predicted class's relative compatibility with detector confidence. The \emph{Base-Confusability Guard} continuously attenuates scores according to relative base-versus-novel evidence.
	\paragraph{Contributions.}
	\begin{enumerate}[leftmargin=*,topsep=2pt,itemsep=1pt]
		\item We combine contextual novel-class competition with base-versus-novel
			evidence in full PTPC and a native-descriptor Guard interface.
		\item Paired VOC and COCO evaluations show ranking gains on CNN detectors
			and foundation-model detectors, with all Guard parameters selected on
			the other dataset for the latter. Both native hosts improve in AP,
			AP50, ECE, and Brier score.
		\item Controlled ablations examine the scoring mechanisms, while a fixed-output bound identifies remaining ranking headroom.
	\end{enumerate}
	\newpage
	\section{Related Work}
	\label{sec:related}
	
\paragraph{Detector adaptation and post-hoc rescoring.}
Few-shot detectors learn novel categories through meta-learning,
feature reweighting, or fine-tuning~\cite{attention_rpn,fsrw,tfa,meta_rcnn}.
Model Calibration~\cite{fsod_mc} changes detector components and training
objectives to reduce bias. Other methods use support examples to adapt
classification or representations: TIDE~\cite{tide_fsod} uses a dynamic
classifier and cross-attention at test time; PDA~\cite{pda_fsod} learns a
projection and optional prototype-conditioned RoI alignment;
PS-TTL~\cite{ps_ttl} updates a teacher detector using prototype-derived soft
labels. PTPC rescores detections after NMS. It builds on DeFRCN's
Prototypical Calibration Block (PCB)~\cite{defrcn}, which combines detector
confidence with assigned-class prototype similarity using RoIAlign features.
PTPC extends this comparison to competing novel prototypes and adds a
separate comparison against base classes.

\paragraph{Prototypes and foundation-model FSOD.}
A prototype is a representative feature vector for a class, often
formed by averaging the features of its labeled examples.
Prototypical Networks~\cite{prototypical_net} use class prototypes
for metric-based few-shot learning. In FSOD, prototypes are widely
used for support-feature aggregation, class conditioning, and
refinement~\cite{s_adp,cme,icpe,fsod_up}.
Foundation-model methods use pretrained representations in different ways:
DE-ViT compares region features with class and background prototypes
~\cite{devit}; FM-FSOD uses foundation-model features for proposal
classification~\cite{fm_fsod}; and VisTex uses visual exemplars to prompt a
vision-language detector~\cite{vistex}. No Time to Train uses reference-to-query
correspondences in a training-free reference-based segmentation/detection
pipeline~\cite{no_time_to_train}, while FSOD-VFM combines proposal generation,
segmentation, and graph-based score refinement~\cite{fsod_vfm}.

\paragraph{Detection confidence calibration.}
Classification calibration measures how well confidence agrees with class
correctness~\cite{guo_calibration}. Detection calibration also accounts for
box localization and which detections are evaluated.
Prior work studies both detector calibration and its measurement.
Examples include multivariate calibration and D-ECE~\cite{d_ece},
localization-aware measures~\cite{laece}, and density-based
estimation of calibration error~\cite{density_od_calibration}.
Calibration based on box size~\cite{box_size_bias} or IoU-based
modeling of duplicate detections~\cite{iou_aware_calibration}
can improve confidence reliability and detection performance.
Kuzucu et al.~\cite{kuzucu_calibration} show that detection
thresholds and evaluation metrics can affect comparisons
between methods. PTPC adjusts confidence scores using region-specific evidence, which can reorder detections and change AP. A strictly increasing calibration map, however, preserves their order within each class and leaves AP unchanged for the same detections. We therefore assess PTPC’s effect on detection ranking separately from how reliably its confidence scores reflect correctness.
	
	\section{Methods}
	\label{sec:method}
\begin{figure*}[!t]
	\centering
	\includegraphics[width=0.78\textwidth]{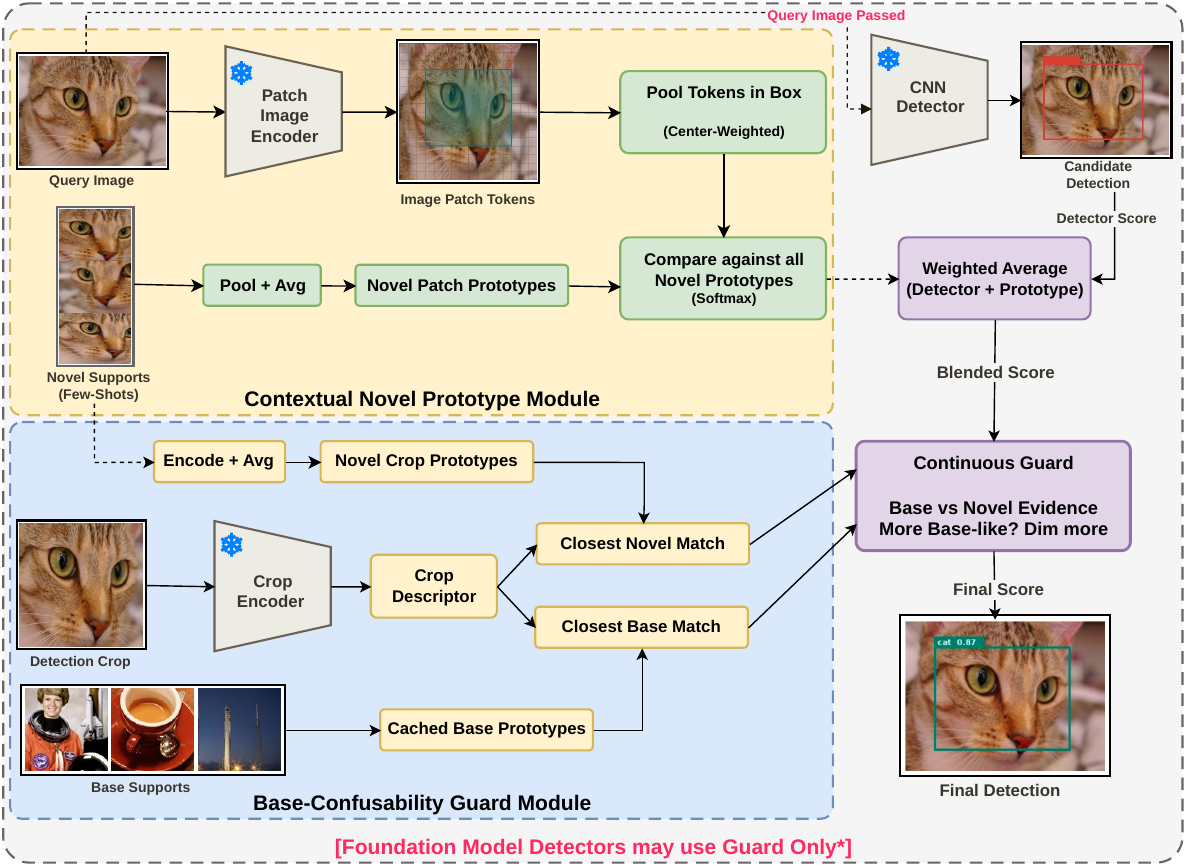}
		\caption{\textbf{PTPC overview.}
			The novel-prototype module pools patch features inside each box
			into one descriptor and compares it with novel-class prototypes.
			The Guard uses the relative strength of base and novel matches
			to reduce the confidence score. Full PTPC uses both modules,
			while compatible foundation-model detectors can use the Guard
			on its own.}
	\label{fig:pipeline}
\end{figure*}

	For each detection labeled as a novel class, PTPC compares
	its region features with support prototypes and updates
	its confidence score (Fig.~\ref{fig:pipeline}).
	The contextual module measures compatibility with the predicted
	label relative to other novel classes. The Guard compares the region's closest novel-class prototype
	with its closest base-class prototype. Full PTPC applies these modules
	in sequence, while compatible detectors can use the Guard alone.

	\subsection{Problem Setting}
	\label{sec:problem_setting}
	
	Following the standard few-shot object detection formulation
	\cite{attention_rpn,fsrw,tfa,defrcn},
	categories are partitioned into disjoint base and novel sets
	$C_b$ and $C_n$.
	The base data $\mathcal{D}_{\mathrm{base}}$ contain abundant
	annotations, while $\mathcal{D}_{\mathrm{novel}}$ provides $K$ labeled
	support examples per novel class.
	
	Let $D$ denote a few-shot detector whose parameters remain fixed
	during rescoring. For a query image
	$I \in [0,1]^{H_I \times W_I \times 3}$, its post-NMS detection set is
	\begin{equation}
		\label{eq:detections}
		\mathcal{Y}_D(I)
		=
		\left\{(b_i,c_i,s_i^d)\right\}_{i=1}^{N_I},
	\end{equation}
	where $b_i$ is an axis-aligned box in pixel coordinates,
	$c_i \in C_b \cup C_n$ is the predicted class, and
	$s_i^d \in [0,1]$ is the native confidence score. 
	
	Our goal is to refine the scores of novel-labelled detections while
	preserving every box, class label, and detection identity.
	Base-labelled detections retain their original scores:
	$\hat{s}_i = s_i^d$ for $c_i \in C_b$.

	\subsection{Frozen Encoder for Full PTPC}
	\label{sec:encoder}
	PTPC uses a frozen foundation-model encoder \(\phi\) whose full-image forward
	pass exposes a spatial grid of patch tokens. We take the normalized
	final-block spatial tokens, exclude prefix tokens, and apply each checkpoint's
	native color conversion and channel normalization. Let \(S_{\phi}\) denote the
	encoder's square input resolution and let \(R(I)\) include this preprocessing
	and the deterministic square resize used by the implementation. The encoder
	maps the resized image to a grid of patch tokens,
	\begin{equation}\label{eq:encoder_map}
	\phi:\mathbb{R}^{S_{\phi} \times S_{\phi} \times 3}
	\rightarrow \mathbb{R}^{H \times W \times d},
	\qquad
	Z=\phi(R(I)),
	\end{equation}
	where \(H,W\) are the token-grid height and width, \(d\) the embedding
	dimension, and \(Z_{u,v} \in \mathbb{R}^d\) the token at grid row \(u\) and
	column \(v\). Flattening the grid gives \(T(I)=\{(p_r,t_r)\}_{r=1}^{HW}\) with
	\(t_r=Z_{u,v}\) at flat index \(r=(u-1)W+v\) and patch-center coordinate
	\(p_r=(x_r,y_r)\in[0,S_{\phi}]^2\) given by
	\begin{equation}\label{eq:patch_centers}
	x_r=\frac{v-\tfrac{1}{2}}{W}\,S_{\phi},
	\qquad
	y_r=\frac{u-\tfrac{1}{2}}{H}\,S_{\phi} ,
	\end{equation}
	placing each token at the center of its grid cell.

	\subsection{Contextual Novel-Prototype Module}
	\label{sec:novel_module}
	\paragraph{Token selection inside each detector box.}
	Let \(\Pi\) be the deterministic rescaling map from the original image frame
	to the \(S_{\phi}\times S_{\phi}\) encoder frame:
	\begin{equation}\label{eq:box_rescale}
	\begin{gathered}
	\tilde b_i=\Pi(b_i)=(\tilde x_i^1,\tilde y_i^1,\tilde x_i^2,\tilde y_i^2),\\[2pt]
	\tilde x_i^j=S_{\phi}\,\frac{x_i^j}{W_I},
	\qquad
	\tilde y_i^j=S_{\phi}\,\frac{y_i^j}{H_I},
	\qquad j\in\{1,2\},
	\end{gathered}
	\end{equation}
	with center \(p_{b_i}=(x_{b_i},y_{b_i})=\bigl(\tfrac{1}{2}(\tilde x_i^1+\tilde x_i^2),\,
	\tfrac{1}{2}(\tilde y_i^1+\tilde y_i^2)\bigr)\).
	Using the token centers \(p_r=(x_r,y_r)\) from
	Eq.~\eqref{eq:patch_centers}, let
	\(\Omega_{\mathrm{in}}(b_i)=\{r \mid \tilde x_i^1\leq x_r\leq \tilde x_i^2,\;
	\tilde y_i^1\leq y_r\leq \tilde y_i^2\}\) collect the token indices
	\(r\in\{1,\ldots,HW\}\) whose centers fall inside the rescaled box. PTPC
	then selects
	\begin{equation}\label{eq:token_select}
	\Omega(b_i)=
	\begin{cases}
		\Omega_{\mathrm{in}}(b_i), & \Omega_{\mathrm{in}}(b_i)\neq\emptyset, \\[2pt]
		\bigl\{\arg\min_{r} \|p_r-p_{b_i}\|_2\bigr\}, & \text{otherwise},
	\end{cases}
	\end{equation}
	falling back to the nearest token whenever no center lies inside the rescaled
	box so that \(\Omega(b_i)\) is never empty.
	
	\paragraph{Center-weighted RoI pooling.}
	Gaussian pooling emphasizes box-center tokens while retaining their
	full-image context.
	For box width \(w_i\), height \(h_i\), and token stride
	\(\delta=\min(S_{\phi}/W,S_{\phi}/H)\), set
	\(\sigma_{x,i}=\max(w_i/2,\delta)\),
	\(\sigma_{y,i}=\max(h_i/2,\delta)\), and
	\(d_{r,i}=\bigl((x_r-x_{b_i})/\sigma_{x,i}\bigr)^2+\bigl((y_r-y_{b_i})/\sigma_{y,i}\bigr)^2\);
	with \(\operatorname{norm}(z)=z/\|z\|_2\), the descriptor is
	\begin{equation}\label{eq:patch_desc}
	\begin{gathered}
	q_p(I,b_i)=
	\operatorname{norm}\!\Bigl(
	\textstyle\sum_{r\in\Omega(b_i)} a_r(b_i)\,\operatorname{norm}(t_r)
	\Bigr),\\[2pt]
	a_r(b_i)=e^{-d_{r,i}/2}\Big/\textstyle\sum_{u\in\Omega(b_i)}e^{-d_{u,i}/2} .
	\end{gathered}
	\end{equation}

	\paragraph{Novel patch supports and prototypes.}
	For each novel class \(c\in C_n\) with \(K\)-shot support set
	\(\mathcal{S}_c=\{(I_c^j,b_c^j)\}_{j=1}^{K}\), applying the same extractor
	(Eqs.~\eqref{eq:box_rescale}--\eqref{eq:patch_desc}) to every support pair and
	averaging over the \(K\) shots gives the class patch prototype
	\(\mu_c^p=\operatorname{norm}\bigl(\tfrac{1}{K}\sum_{j} q_p(I_c^j,b_c^j)\bigr)\).
	
	\paragraph{Competitive compatibility over novel classes.}
	Given a query detection \((b_i,c_i)\), PTPC compares the patch-level query
	descriptor with all novel patch prototypes by competitive scoring over the
	novel label space:
	\begin{equation}\label{eq:competitive}
	s_p(b_i,c)
	=
	\frac{
		\exp\!\left(q_p(I,b_i)^\top \mu_c^p / \tau\right)
	}{
		\sum_{c' \in C_n}
		\exp\!\left(q_p(I,b_i)^\top \mu_{c'}^p / \tau\right)
	}.
	\end{equation}
	The inner products are cosine similarities because the descriptors
	and prototypes are normalized; \(\tau>0\) controls the sharpness of
	the comparison. The predicted label receives less weight when
	competing novel prototypes also match the region well.
	We evaluate \(s_p(b_i,c_i)\) at the detector's existing label.
	This score measures relative compatibility within \(C_n\), rather
	than the probability of a correct detection: base classes and
	background are absent from the denominator, and its scale depends
	on \(|C_n|\).

	\paragraph{Fusion with detector confidence.}
	PTPC fuses this novel-prototype evidence with the
	original detector confidence:
	\begin{equation}\label{eq:fusion}
	s_{\mathrm{fuse}}(b_i)
	=
	w_d\,s_i^d
	+
	w_{\phi}\,s_p(b_i,c_i),
	\qquad
	w_d+w_{\phi}=1 ,
	\end{equation}
	with \(w_d,w_{\phi}\in[0,1]\): the frozen-encoder branch is a corrective
	signal driven by the novel support set, not a replacement detector. Following
	the common PCB evaluation interface, the novel module evaluates
	Eq.~\eqref{eq:fusion} only where the native score satisfies
	\(\ell_N<s_i^d\leq u_N\); outside this band we set
	\(s_{\mathrm{fuse}}(b_i)=s_i^d\).
		\subsection{Base-Confusability Guard Module}
	\label{sec:guard_module}
	
	A base-class object can receive high novel compatibility when one novel
	prototype fits better than the others. The Guard adds a base-class reference.
	The binary-limit Guard-descriptor ablation gives similar mean AP50
	with crop-CLS and patch-RoI features (supplement).

	\paragraph{Using the detector's region features.}
	Some foundation-model detectors already compute a region feature
	\(h_D(I,b_i)\) for every final detection. In that case we set
	\(q_g^D(I,b_i)=\operatorname{norm}(h_D(I,b_i))\). The host adapter must expose
	the same semantic feature space for annotated support regions. Query and
	support localization mechanisms need not be identical---for example, a host
	may expose mask-pooled query features but only box-derived support
	masks---and each such choice is reported.

	\paragraph{Crop-level guard descriptor.}
	Let \(\operatorname{crop}(I,b_i)\in[0,1]^{S\times S\times 3}\) be the region
	inside \(b_i\), cropped from \(I\) and resized to the encoder crop resolution
	\(S\times S\), and let \(\phi_g\) be the frozen encoder's native global
	crop representation: its CLS embedding when a prefix token is defined, and
	its pre-logit global pool otherwise (as for prefix-free SigLIP models). It
	shares weights with \(\phi\) and differs only in input (a crop at resolution
	\(S\)) and output (one global embedding instead of the spatial patch grid).
	The crop-level descriptor is
	\(q_g(I,b_i)=\operatorname{norm}(\phi_g(\operatorname{crop}(I,b_i)))
	\in\mathbb{R}^d\).
	For compactness, write \(\bar q_g=q_g\) for full PTPC and
	\(\bar q_g=q_g^D\) for a native-host adapter.

	\paragraph{Novel and cached base region prototypes.}
	Applying \(\bar q_g\) to the novel support set \(\mathcal{S}_c\) and averaging over
	the \(K\) shots yields the novel region prototype \(\mu_c^g\); the same
	descriptor applied to \(M_k\) retained crops of each base class \(k\in C_b\)
	yields a cached base prototype \(\nu_k^g\), used only as negative evidence:
	\begin{equation}\label{eq:base_prototype}
	\begin{gathered}
	\mu_c^g = \operatorname{norm}\Bigl(\tfrac{1}{K}\textstyle\sum_{j} \bar q_g(I_c^j,b_c^j)\Bigr),\\[2pt]
	\nu_k^g = \operatorname{norm}\Bigl(\tfrac{1}{M_k}\textstyle\sum_{m} \bar q_g(I_k^m,b_k^m)\Bigr).
	\end{gathered}
	\end{equation}

	\paragraph{Multiplicative score suppression.}
	The Guard compares \(\bar q_g(I,b_i)\) against the nearest novel and nearest base
	region prototype,
	\(\delta_i^{+}=\max_{c\in C_n}\bar q_g(I,b_i)^{\!\top}\mu_c^g\) and
	\(\delta_i^{-}=\max_{k\in C_b}\bar q_g(I,b_i)^{\!\top}\nu_k^g\).
	The maximum over \(C_n\) deliberately asks whether the region resembles the
	\emph{novel set}. Label-specific
	novel competition is the role of the novel-prototype module; the supplementary reference-set
	audit separately tests using only \(\mu_{c_i}^g\) as the positive reference.
	Because maxima depend on the number of candidates, the
	same analysis also varies the number of retained base classes; changing crops
	per prototype \(M_k\) is a separate source of variation.

	The input \(s_i^{\mathrm{in}}\) is \(s_{\mathrm{fuse}}(b_i)\) for full PTPC
	and \(s_i^d\) for native Guard-only use. Eligibility uses the Boolean mask
	\(B_i=\mathbf{1}[\ell_G<s_i^{\mathrm{in}}\leq u_G]\), not a slice of
	a presumed score-sorted prefix. In full PTPC this mask is recomputed after the
	novel module. For eligible detections, the Guard smoothly reduces confidence
	as the strongest base-class match exceeds the strongest novel-class match.
	The margin \(m\) sets the midpoint of this transition. With \(\sigma\) the
	logistic sigmoid and margin temperature \(\eta>0\),
	\begin{equation}\label{eq:guard_suppress}
	s_{\mathrm{final}}(b_i)=s_i^{\mathrm{in}}\!\left[
	1-(1-\gamma)B_i\,\sigma\!\left(
	\frac{\delta_i^- - \delta_i^+ - m}{\eta}\right)\right],
	\end{equation}

	where \(0\le\ell_G<u_G\le1\) and \(\gamma\in(0,1]\).
	For eligible detections, the multiplier approaches one when the
	base--novel similarity gap is far below \(m\), and \(\gamma\)
	when it is far above \(m\); \(\eta\) controls the transition width.
	For example, with \(s_i^{\mathrm{in}}=0.8\) and \(\gamma=0.3\),
	an eligible detection at \(\delta_i^- - \delta_i^+=m\) receives
	a multiplier of \(0.65\), giving a final score of \(0.52\).
	Increasing the gap to \(m+2\eta\) lowers the score smoothly to
	approximately \(0.31\).
	The binary-limit control replaces
	\(\sigma((\delta_i^- - \delta_i^+ - m)/\eta)\) with
	\(\mathbf{1}[\delta_i^- - \delta_i^+>m]\), corresponding to
	\(\eta\downarrow0\) away from the boundary.
	Unless explicitly marked as a binary limit,
	``Guard'' and ``PTPC'' refer to the continuous rule.

	\paragraph{Caching and query-time cost.}
	Support prototypes are computed once. The deployed full crop-CLS path caches
	\((2|C_n|+|C_b|)d\) scalars; Guard-only or a patch-RoI composition that shares
	the novel supports caches \((|C_n|+|C_b|)d\). Query inference uses one
	full-image pass for the novel module; a crop-CLS Guard additionally encodes its
	eligible crops. Native Guard-only transfer instead reuses host descriptors and
	adds only prototype-similarity matrix products, with no new query encoder pass.
	Exact complexity, cache accounting, latency, and hardware are supplementary.

	\paragraph{Rescoring and probability calibration.}
	\label{sec:score_vs_probability}
	Region-dependent rescoring can change within-class order and AP. For a final
	score \(s\in(0,1)\), temperature scaling
	\begin{equation}\label{eq:final_temperature}
	 p_T(s)=\sigma\!\left(\frac{\operatorname{logit}(s)}{T_{\mathrm{cal}}}\right),
	 \qquad T_{\mathrm{cal}}>0.
	\end{equation}
	is strictly increasing: \(T_{\mathrm{cal}}=.5\) maps .30/.70 to approximately
	.155/.845 without changing order. It can improve ECE or Brier while preserving
	AP on the same population, without new filtering, truncation, or quantization
	ties. The region-specific temperatures \(\tau\) and \(\eta\) can change rank
	and differ from \(T_{\mathrm{cal}}\). We report final-score calibration and
	its fitting-label budget separately.

		\section{Experiments}
	\subsection{Experimental Setup}
	\label{sec:protocol}
	
	\paragraph{Benchmarks and paired protocol.}
	\label{sec:scope}
	We evaluate full PTPC with DeFRCN~\cite{defrcn} and MFDC~\cite{mfd} on
	PASCAL~VOC~\cite{pascal_voc} and MS~COCO~\cite{coco} under the SNIDA
	protocol~\cite{snida}; FSCE~\cite{fsce} is a supplementary detector-family
	control. Guard-only transfer uses FSOD-VFM~\cite{fsod_vfm} and
	No-Time-to-Train~\cite{no_time_to_train}. Our CNN rows use the authors' code
	and canonical seed-0 supports. Every paired comparison shares the checkpoint,
	support, post-NMS boxes, labels, detection identities, count, and order;
	only scores change.

	\paragraph{Frozen configuration and label accounting.}
	\label{sec:implementation}
	Full PTPC uses DINOv2-B/14,
	\((w_d,w_{\phi},\tau)=(.4,.6,.1)\),
	\((m,\gamma)=(.05,.3)\), score bands \((.05,1]\), and \(M=20\) cached base
	crops per class. Its non-\(\eta\) tuple is selected once on labelled VOC
	Split~1 development data and then frozen across detectors, other splits, and
	COCO. For native-host transfer, \emph{every} Guard parameter is selected on the
	other benchmark; target labels only form the normal \(K\)-shot prototypes.
	Auxiliary diagnostics use a test-disjoint 1,000-image labelled population and
	are excluded from strict-\(K\)-shot claims. 
	Complete tuples and grids, preprocessing, label exclusions, identity hashes,
	and probability-map fitting are specified in the supplement.

	\paragraph{Metrics.}
	We report AP, AP50, and AP75. Same-class
	one-to-one matching at IoU\(\geq.5\) defines correctness for 15-bin
	ECE~\cite{guo_calibration} and Brier score. Class-balanced
	LaECE\(_0\)~\cite{kuzucu_calibration,laece}, threshold sweeps, calibration
	baselines, and full definitions are supplementary.
	
	\subsection{Main Results}
	\label{sec:main_results}

	\paragraph{PASCAL VOC.}
	On PASCAL~VOC (Table~\ref{tab:voc_transfer_detail}), canonical PTPC-B
	improves the identical DeFRCN outputs from 49.6 to 61.4 mean AP50 and MFDC
	from 57.7 to 63.3, improving all 30 paired detector--shot cells. Gains persist
	at 10-shot, so they are not explained only by stabilizing a one-shot prototype;
	the smaller MFDC gain instead tracks its lower remaining ranking headroom.
	On the native hosts, FSOD-VFM rises 78.2\(\to\)80.1 and
	No Time rises 68.1\(\to\)69.7 mean AP50, each improving all 15 cells.
	Published retraining and proposal-replacement methods provide context.
	
	\begin{table*}[!t]
		\centering
			\caption{\textbf{PASCAL VOC novel AP50.} Published rows use their original
				protocols; our paired rows share seed-0 detector outputs. Guard rows rescore
				the corresponding \emph{our impl.} host with COCO-selected \(\eta=.04\) and
				no extra VOC labels. \(^{\dagger}\)Our No-Time reproduction uses box-derived,
				not offline-SAM, support masks. Binary/encoder controls are supplementary.
				\textbf{Bold}/\underline{underlined}: best/second best per column.}
		\label{tab:voc_transfer_detail}
		\begingroup
		\footnotesize
		\setlength{\tabcolsep}{2.0pt}
		\renewcommand{\arraystretch}{1.0}
		\begin{tabular*}{\textwidth}{@{\extracolsep{\fill}}lccccc@{\hspace{2pt}\vrule width 0.3pt\hspace{2pt}}ccccc@{\hspace{2pt}\vrule width 0.3pt\hspace{2pt}}ccccc@{\hspace{2pt}\vrule width 0.3pt\hspace{2pt}}c@{}}
				\toprule
				\multirow{2}{*}{Method} &
				\multicolumn{5}{c}{Novel Split 1} &
				\multicolumn{5}{c}{Novel Split 2} &
				\multicolumn{5}{c}{Novel Split 3} &
				\multirow{2}{*}{Mean} \\
				\cmidrule(lr){2-6}\cmidrule(lr){7-11}\cmidrule(lr){12-16}
				& 1 & 2 & 3 & 5 & 10 & 1 & 2 & 3 & 5 & 10 & 1 & 2 & 3 & 5 & 10 & \\
				\midrule
				
				Norm-VAE~\cite{norm_vae}, CVPR 2023 & 62.1 & 64.9 & 67.8 & 69.2 & 67.5 & 39.9 & 46.8 & 54.4 & 54.2 & 53.6 & 58.2 & 60.3 & 61.0 & 64.0 & 65.5 & 59.3 \\
				DeFRCN~\cite{defrcn}, ICCV 2021 (our impl.) & 48.9 & 56.3 & 54.5 & 60.4 & 56.1 & 28.4 & 39.5 & 47.5 & 52.1 & 47.0 & 43.7 & 47.2 & 51.2 & 54.6 & 56.9 & 49.6 \\
				MFDC~\cite{mfd}, ECCV 2022 (our impl.) & 61.7 & 66.1 & 60.9 & 68.8 & 66.5 & 41.3 & 41.1 & 45.5 & 54.8 & 52.9 & 58.0 & 60.7 & 59.1 & 63.0 & 64.5 & 57.7 \\
				SNIDA-MFDC~\cite{snida}, CVPR 2024 & 64.9 & 67.9 & 69.7 & 71.4 & 70.5 & 42.2 & 47.8 & 54.5 & 56.6 & 54.9 & 58.1 & 61.3 & 60.7 & 63.6 & 66.0 & 60.7 \\
				MPAD~\cite{mpad}, ICLR 2025 & 69.1 & 69.5 & 69.6 & 69.9 & 68.9 & 58.4 & 59.7 & 61.8 & 61.8 & 63.5 & \best{70.1} & 69.8 & 69.9 & 70.4 & 71.4 & 66.9 \\
				\midrule
				\multicolumn{17}{l}{\textit{ViT / Foundation-Model methods}} \\
				\midrule
				DE-ViT-B~\cite{devit}, CoRL 2024 & 56.9 & 61.8 & 68.0 & 73.9 & 72.8 & 45.3 & 47.3 & 58.2 & 59.8 & 60.6 & 58.6 & 62.3 & 62.7 & 64.6 & 67.8 & 61.4 \\
				FM-FSOD-L~\cite{fm_fsod}, CVPR 2024 & 40.1 & 53.5 & 57.0 & 68.6 & 72.0 & 33.1 & 36.3 & 48.8 & 54.8 & 64.7 & 39.2 & 50.2 & 55.7 & 63.4 & 68.1 & 53.7 \\
				VisTex-GLIP~\cite{vistex}, ICCV 2025 & 69.4 & 71.8 & 73.4 & 74.6 & 74.8 & \second{66.5} & \second{70.1} & 73.1 & 74.2 & 74.4 & \second{68.9} & 70.2 & 71.1 & 72.3 & 72.6 & 71.8 \\
				No Time to Train~\cite{no_time_to_train}, arXiv 2025 & 70.8 & 72.3 & 73.3 & 77.2 & 79.1 & 54.5 & 67.0 & 76.3 & 75.9 & 78.2 & 61.1 & 67.9 & 71.3 & 70.8 & 72.6 & 71.2 \\
				No Time to Train (our impl.)\(^{\dagger}\) & 71.9 & 70.8 & 64.0 & 69.9 & 76.5 & 54.6 & 62.9 & 71.6 & 72.7 & 74.1 & 57.7 & 65.2 & 68.4 & 69.3 & 71.5 & 68.1 \\
				FSOD-VFM~\cite{fsod_vfm}, ICLR 2026 & 77.5 & 82.3 & 83.0 & 85.8 & 85.8 & 64.8 & 68.0 & 77.4 & 79.5 & 81.6 & 65.3 & 75.1 & 78.7 & 78.2 & 79.3 & 77.5 \\
				\quad(our impl.) & \second{77.9} & \second{83.0} & \second{84.0} & \second{86.6} & \second{86.5} & 65.4 & 69.2 & \second{78.5} & \second{79.8} & \second{82.2} & 65.5 & \second{75.5} & \second{79.7} & \second{79.0} & \second{80.3} & \second{78.2} \\
				\midrule
				Ours (DeFRCN + PTPC-B) & 64.7 & 69.7 & 70.5 & 73.6 & 71.8 & 38.0 & 46.4 & 58.0 & 60.6 & 60.1 & 56.3 & 58.6 & 61.6 & 65.1 & 66.4 & 61.4 \\
				Ours (MFDC + PTPC-B) & 70.2 & 67.4 & 73.6 & 75.9 & 76.4 & 42.0 & 43.6 & 56.0 & 60.1 & 60.5 & 60.8 & 63.3 & 64.2 & 67.2 & 68.4 & 63.3 \\
				\midrule
				Ours (No Time + Guard)\(^{\dagger}\)
					& 73.8 & 73.3 & 67.0 & 73.2 & 79.4
					& 55.0 & 63.7 & 72.8 & 73.9 & 75.1
					& 59.0 & 66.9 & 69.1 & 70.3 & 72.2 & 69.7 \\
				Ours (FSOD-VFM + Guard)
					& \best{81.5} & \best{84.6} & \best{85.4} & \best{88.3} & \best{88.3}
					& \best{67.6} & \best{73.2} & \best{81.8} & \best{82.3} & \best{84.0}
					& 67.3 & \best{76.5} & \best{80.4} & \best{79.8} & \best{81.0} & \best{80.1} \\
				\bottomrule
		\end{tabular*}
		\endgroup
	\end{table*}

	\paragraph{MS COCO.}
	\label{sec:coco_extension}
	On MS~COCO (Table~\ref{tab:coco_transfer}), canonical PTPC-B improves its
	paired DeFRCN detector from 15.7 to 18.1 mean AP (\(+2.4\)) and MFDC from
	16.4 to 18.8 (\(+2.5\)), improving all 12 paired cells. The smaller one-shot
	gains are consistent with noisier novel prototypes, yet the improvement remains
	broadly stable from two shots onward rather than vanishing with \(K\).
	FSOD-VFM rises 39.8\(\to\)40.4 mean AP; No Time rises
	36.3\(\to\)37.1 at 10 shots and 37.0\(\to\)37.7 at 30 shots. These gains
	show that the relative scoring cues transfer across datasets and native hosts.
	Methods that replace the output set can also change proposals or labels.
	
	\begin{table*}[!t]
		\centering
			\caption{\textbf{MS COCO novel AP.} Published protocols are unpaired; our
				rows share seed-0 outputs. Guard rows use VOC-selected \(\eta=.01/.005\)
				for FSOD-VFM/No Time and no extra COCO labels. \(^{\dagger}\)Box-derived-mask
				No-Time reproduction; lower shots are nested support prefixes.
				\textbf{Bold}/\underline{underlined}: best/second best per column.}
		\label{tab:coco_transfer}
		{\footnotesize
			\setlength{\tabcolsep}{2.5pt}
			\renewcommand{\arraystretch}{1.0}
			\begin{tabular*}{\textwidth}{@{\extracolsep{\fill}}lcccccc@{\hspace{3pt}\vrule width 0.3pt\hspace{3pt}}c@{}}
				\toprule
				Method & 1 & 2 & 3 & 5 & 10 & 30 & Mean \\
				\midrule
				DeFRCN~\cite{defrcn}, ICCV 2021 (our impl.) & 9.3 & 12.9 & 14.8 & 16.1 & 18.5 & 22.6 & 15.7 \\
				MFDC~\cite{mfd}, ECCV 2022 (our impl.) & 10.8 & 13.9 & 15.0 & 16.4 & 19.4 & 22.7 & 16.4 \\
				SNIDA-MFDC~\cite{snida}, CVPR 2024 & 12.0 & 15.4 & 16.4 & 17.8 & 20.7 & 23.8 & 17.7 \\
				OWOBJ-DeFRCN~\cite{owobj}, CVPR 2025 & 11.9 & 15.6 & 17.9 & 19.4 & 23.8 & 26.4 & 19.2 \\
				MPAD-DeFRCN~\cite{mpad}, ICLR 2025 & 18.3 & 18.5 & 18.8 & 18.9 & -- & -- & -- \\
				\midrule
				\multicolumn{8}{l}{\textit{ViT / Foundation-Model methods}} \\
				\midrule
				DE-ViT-L~\cite{devit}, CoRL 2024 & -- & -- & -- & -- & 34.0 & 34.0 & -- \\
				FM-FSOD-L~\cite{fm_fsod}, CVPR 2024 & 5.7 & 11.0 & 15.7 & 21.9 & 27.7 & 37.0 & 19.8 \\
				VisTex-GLIP~\cite{vistex}, ICCV 2025 & \best{47.9} & \best{51.8} & \best{52.2} & \best{52.6} & \best{52.7} & \best{53.6} & \best{51.8} \\
				No Time to Train~\cite{no_time_to_train}, arXiv 2025 & -- & -- & -- & -- & 36.6 & 36.8 & -- \\
				No Time to Train (our impl.)\(^{\dagger}\) & -- & -- & -- & -- & 36.3 & 37.0 & -- \\
				FSOD-VFM~\cite{fsod_vfm}, ICLR 2026 & -- & -- & -- & -- & 44.0 & 45.8 & -- \\
				\quad(our impl.) & 27.0 & 35.0 & 40.4 & 43.6 & 45.5 & 47.3 & 39.8 \\
				AgentDet-Qwen3-8b~\cite{agentdet}, CVPR 2026 & 9.4 & 10.8 & 16.1 & 23.9 & 31.6 & 37.5 & 21.6 \\
				\midrule
				Ours (DeFRCN + PTPC-B) & 10.5 & 15.7 & 17.4 & 18.6 & 21.1 & 25.1 & 18.1 \\
				Ours (MFDC + PTPC-B) & 12.5 & 17.0 & 17.7 & 19.6 & 21.7 & 24.6 & 18.8 \\
				\midrule
				Ours (No Time + Guard)\(^{\dagger}\)
					& -- & -- & -- & -- & 37.1 & 37.7 & -- \\
				Ours (FSOD-VFM + Guard)
					& \second{27.1} & \second{35.2} & \second{41.1} & \second{44.6} & \second{46.4} & \second{48.0} & \second{40.4} \\
				\bottomrule
			\end{tabular*}
		}
	\end{table*}

	\subsection{Ablations and Scope}
	\label{sec:ablations}

	\input{sec/variance_camera_ready}

	\input{sec/repeated_ablations}

	\paragraph{Continuous Guard and rule selection.}
	On FSOD-VFM outputs, the continuous Guard exceeds its binary limit by
	0.28 VOC AP50 and 0.11 COCO AP,
	wins 14/21 AP and 18/21 AP50 comparisons against the binary limit,
	and improves over native in all 21 settings.
	The direction persists for DeFRCN/MFDC (VOC +0.672/+0.596;
	COCO +0.0816/+0.0898) and No-Time (+0.39 VOC AP50, +0.04 COCO AP).
	Thus continuity modestly refines the main gain.

	\paragraph{Mechanism controls.}
	Absolute-only rules remain at native AP50 (78.19/78.26 versus 78.23), while the
	binary-limit relative Guard reaches 79.75. Temperature
	fitting reduces native ECE from 0.150 to 0.040 and binary-limit Guard ECE/Brier to
	0.0117/0.0064 without changing AP. Full auxiliary-label diagnostics are
	supplementary.

	\paragraph{Encoder robustness.}
	All eight encoders in Table~\ref{tab:encoder_robustness} exceed the MFDC baseline,
	including CLIP and SigLIP, while DINOv2-L is strongest on this split. The
	non-monotonic DINOv2 scale trend argues against capacity alone explaining the
	gain; all-split VOC and COCO sweeps are supplementary.

	\begin{table}[t]
	\centering
	\caption{\textbf{Frozen-encoder robustness on MFDC VOC Split~1.}
		Novel AP50; only the encoder changes. Each encoder
		uses its deployed input resolution and patch size.}
	\label{tab:encoder_robustness}
	\begingroup\footnotesize\setlength{\tabcolsep}{4.5pt}
	\begin{adjustbox}{max width=\linewidth}
	\begin{tabular}{@{}lcccccc@{}}
		\toprule
		Foundation model & 1 & 2 & 3 & 5 & 10 & Mean \\
		\midrule
		MFDC (no PTPC) & 61.70 & 66.10 & 60.90 & 68.80 & 66.50 & 64.80 \\
		\midrule
		\multicolumn{7}{@{}l}{\textit{DINOv2}~\cite{dinov2}} \\
		DINOv2-S/14 & 67.27 & 61.43 & 71.27 & 74.88 & 74.97 & 69.96 \\
		DINOv2-B/14 & 68.70 & \best{71.10} & 71.10 & 74.80 & 73.60 & 71.86 \\
		DINOv2-L/14 & \best{69.06} & 68.37 & \best{72.97} & \best{76.19} & \best{76.93} & \best{72.70} \\
		DINOv2-G/14 & 68.45 & 59.81 & 70.97 & 74.78 & 75.64 & 69.93 \\
		\midrule
		\multicolumn{7}{@{}l}{\textit{CLIP}~\cite{clip}} \\
		CLIP-B/16 & 65.69 & 59.16 & 68.06 & 71.78 & 71.00 & 67.14 \\
		CLIP-L/14 & 64.29 & 62.99 & 68.20 & 74.86 & 72.94 & 68.66 \\
		\midrule
		\multicolumn{7}{@{}l}{\textit{SigLIP}~\cite{siglip}} \\
		SigLIP-B/16 & 59.95 & 63.58 & 68.29 & 74.53 & 75.40 & 68.35 \\
		SigLIP-L/16 & 59.44 & 54.11 & 66.05 & 72.67 & 74.66 & 65.39 \\
		\bottomrule
	\end{tabular}
	\end{adjustbox}
	\endgroup
\end{table}

	\begin{table*}[!t]
		\centering
		\captionsetup{justification=raggedright,singlelinecheck=false}
		\caption{\textbf{DeFRCN VOC 5-shot factorial ablation.} All rows use the same
			supports; results for each split are novel AP50. \textbf{Bold}/\underline{underlined}: best/second best.}
		\label{tab:design_space}
		\begingroup
		\footnotesize
		\setlength{\tabcolsep}{4.2pt}
		\renewcommand{\arraystretch}{1.0}
		\begin{tabular*}{\textwidth}{@{\extracolsep{\fill}}llcccccccc@{}}
			\toprule
			Encoder & Pooling & Comp. & Guard & Split 1 & Split 2 & Split 3 &
			Mean AP50 & ECE$\downarrow$ & Brier$\downarrow$ \\
			\midrule
			--- & --- & --- & --- & 49.98 & 52.68 & 50.31 & 50.99 & 0.151 & 0.059 \\
			\midrule
			R101 & Crop-CLS & --- & --- & 60.59 & 52.96 & 54.74 & 56.09 & 0.217 & 0.084 \\
			R101 & Crop-CLS & \checkmark & --- & 60.20 & 48.57 & 54.59 & 54.45 & 0.228 & 0.103 \\
			R101 & Crop-CLS & --- & \checkmark & 61.90 & 54.01 & 57.68 & 57.86 & \best{0.114} & \second{0.044} \\
			R101 & Crop-CLS & \checkmark & \checkmark & 62.04 & 51.63 & 57.90 & 57.19 & \second{0.123} & 0.053 \\
			\midrule
			DINOv2-B & Crop-CLS & --- & --- & 65.06 & 56.54 & 60.43 & 60.68 & 0.369 & 0.158 \\
			DINOv2-B & Crop-CLS & \checkmark & --- & 68.80 & 59.51 & 61.61 & 63.31 & 0.205 & 0.073 \\
			DINOv2-B & Crop-CLS & --- & \checkmark & 70.23 & \second{59.76} & 63.75 & 64.58 & 0.166 & 0.054 \\
			DINOv2-B & Crop-CLS & \checkmark & \checkmark & 68.94 & 58.49 & 61.46 & 62.96 & 0.205 & 0.073 \\
			\midrule
			DINOv2-B & Patch-RoI & --- & --- & 65.95 & 56.77 & 60.82 & 61.14 & 0.381 & 0.168 \\
			DINOv2-B & Patch-RoI & \checkmark & --- & 68.05 & 57.26 & 60.00 & 61.77 & 0.240 & 0.102 \\
			DINOv2-B & Patch-RoI & --- & \checkmark & \second{72.11} & 59.05 & \second{65.14} & \second{65.43} & 0.173 & 0.058 \\
			DINOv2-B & Patch-RoI & \checkmark & \checkmark & \best{74.82} & \best{60.31} & \best{67.60} & \best{67.58} & \best{0.114} & \best{0.043} \\
			\bottomrule
		\end{tabular*}
		\endgroup
	\end{table*}

	\begin{figure}[!t]
		\centering
		\begin{tikzpicture}
			\begin{groupplot}[
				group style={group size=1 by 3,vertical sep=.95cm},
				width=.93\columnwidth,
				height=.34\columnwidth,
				ymin=63.8,ymax=66.6,
				ytick={64,65,66},
				tick label style={font=\scriptsize},
				label style={font=\footnotesize},
				title style={font=\scriptsize},
				ymajorgrids,
				grid style={pcbgrid},
				axis line style={black!65},
				enlarge x limits=.08,
			]
			\nextgroupplot[
				title={Novel temperature \(\tau\)},
				ylabel={Mean AP50},
				symbolic x coords={.05,.10,.20,.50,1.0},
				xtick={.05,.10,.20,.50,1.0},
			]
			\addplot+[color=detectorblue,mark=*,thick]
				coordinates {(.05,65.32) (.10,66.16) (.20,66.37) (.50,65.64) (1.0,64.02)};
			\addplot+[only marks,color=detectororange,mark=square*,mark size=3pt]
				coordinates {(.10,66.16)};

			\nextgroupplot[
				title={Guard margin \(m\)},
				ylabel={Mean AP50},
				symbolic x coords={0,.025,.05,.10,.15},
				xtick={0,.025,.05,.10,.15},
			]
			\addplot+[color=detectorblue,mark=*,thick]
				coordinates {(0,65.53) (.025,65.92) (.05,66.16) (.10,66.26) (.15,65.70)};
			\addplot+[only marks,color=detectororange,mark=square*,mark size=3pt]
				coordinates {(.05,66.16)};

			\nextgroupplot[
				title={Suppression \(\gamma\)},
				ylabel={Mean AP50},
				symbolic x coords={.10,.20,.30,.50,.70},
				xtick={.10,.20,.30,.50,.70},
			]
			\addplot+[color=detectorblue,mark=*,thick]
				coordinates {(.10,65.96) (.20,66.07) (.30,66.16) (.50,66.25) (.70,66.37)};
			\addplot+[only marks,color=detectororange,mark=square*,mark size=3pt]
				coordinates {(.30,66.16)};
			\end{groupplot}
		\end{tikzpicture}
		\captionsetup{justification=raggedright,singlelinecheck=false}
		\caption{\textbf{Hyperparameter sensitivity on DeFRCN VOC 5-shot.}
			Three-split mean AP50 for one-at-a-time sweeps. Squares mark the
			Split~1-selected settings; split-wise values are supplementary.}
		\label{fig:hyperparameter_sensitivity}
	\end{figure}

	\paragraph{Robustness and deployment controls.}
	Support budget saturates: \(M=5/20/50\) gives 65.42/66.18/66.34 AP50, whereas
	base coverage \(B=5/10/15\) gives 63.33/64.41/66.18. Detector/novel/full inference takes
	48.5/78.4/112.4\,ms per image; further controls are supplementary.

	\paragraph{Component ablation.}
	\label{sec:design_space}
	Table~\ref{tab:design_space} separates encoder,
	pooling, competition, and Guard. DINOv2 improves crop-CLS AP50
	(56.09\(\to\)60.68) but worsens ECE (0.217\(\to\)0.369). Changing the encoder
	alone does not reproduce the full PTPC result. Competition plus Guard loses 1.62 AP50 with global crops but gains
	2.15 with localized patch-RoI evidence; the complete patch configuration is
	best in mean AP50 and Brier.

	These are binary-limit controls. Native-host experiments omit novel
	competition, isolating the Guard on host descriptors.

	\paragraph{Fixed-output ceiling.}
	At 10-shot, PTPC (21.69 AP) remains 14.87 points below the fixed-label bound
	(Fig.~\ref{fig:fixed_output_ceiling}). Yet the 10/30-shot bounds (36.56/40.35)
	remain below output-changing FSOD-VFM (44.0/45.8)~\cite{fsod_vfm} and VisTex
	(52.7/53.6)~\cite{vistex}, despite remaining ranking headroom.

	\begin{figure}[t]
		\centering
		\begin{tikzpicture}
			\begin{axis}[
				width=\columnwidth,
				height=.62\columnwidth,
				ymin=0,ymax=60,
				symbolic x coords={1,2,3,5,10,30},
				xtick=data,
				xlabel={Shots},
				ylabel={COCO novel AP},
				tick label style={font=\scriptsize},
				label style={font=\footnotesize},
				ymajorgrids,
				grid style={pcbgrid},
				axis line style={black!65},
				legend style={font=\scriptsize,draw=none,fill=none,
					at={(0.5,1.02)},anchor=south,legend columns=2,
					/tikz/every even column/.append style={column sep=4pt}},
			]
			\addplot+[color=detectorblue,mark=*,thick]
				coordinates {(1,12.52) (2,17.03) (3,17.65) (5,19.57) (10,21.69) (30,24.61)};
			\addplot+[color=detectororange,mark=square*,thick,dashed]
				coordinates {(1,21.55) (2,27.11) (3,29.80) (5,33.55) (10,36.56) (30,40.35)};
			\addplot+[color=pcbmuted,mark=triangle*,thick,densely dotted]
				coordinates {(10,44.0) (30,45.8)};
			\addplot+[color=detectorteal,mark=diamond*,thick,dashdotted]
				coordinates {(1,47.9) (2,51.8) (3,52.2) (5,52.6) (10,52.7) (30,53.6)};
			\legend{PTPC,Fixed-label bound,FSOD-VFM,VisTex}
			\end{axis}
		\end{tikzpicture}
		\captionsetup{justification=raggedright,singlelinecheck=false}
		\caption{\textbf{Fixed-output ceiling.} The bound exceeds PTPC but remains
			below methods that can change detector outputs. COCO novel AP.}
		\label{fig:fixed_output_ceiling}
	\end{figure}

	\paragraph{Guard selectivity.}
	Across \(533{,}937\) checks, the crop Guard suppresses 79.9\% of detections
	without novel-ground-truth overlap versus 10.6\% with overlap
	(patch-RoI: 90.7\%/9.8\%). It acts more often on detections without novel-object
	overlap.

	\paragraph{Failure cases and threshold effects.}
	Of 40,583 changed Split~2 5-shot detections, 29,839 are demoted false positives
	and 9,320 are promoted. At threshold 0.5, however, 2,255 false positives cross
	upward versus 1,222 downward, so AP and a chosen operating point can disagree.
	The audit also finds 3,179 poorly localized boxes and 1,139 incorrect labels.
	Increasing margin
	0.05\(\to\)0.15 restores horse recall but costs 0.46 mean AP50.

	\paragraph{Hyperparameter sensitivity.}
	One-at-a-time sweeps (Fig.~\ref{fig:hyperparameter_sensitivity}) span 2.35 AP50
	for \(\tau\), 0.73 for \(m\), and 0.42 for \(\gamma\). Alternatives improve the
	Split~1-selected mean by at most 0.21; uniform pooling changes it by 0.03.

	\section{Conclusion}
	\label{sec:conclusion}

	PTPC improves detection ranking through comparisons with competing novel
	and base prototypes. Gains are largest on the CNN baselines. On FSOD-VFM
	and our No-Time reproduction, the standalone Guard provides smaller
	improvements, with paired bootstrap intervals supporting positive mean
	gains on both datasets.

	\paragraph{Limitations.}
	PTPC cannot fix missed objects, poor
	boxes, or wrong labels; confusable classes can trade threshold recall for precision.
	The continuous Guard does not consistently improve calibration over its
	binary limit. Native transfer needs compatible descriptors
	and representative base support and is tested only on FSOD-VFM and our box-mask
	No-Time reproduction. Auxiliary 1,000-image studies are not strict \(K\)-shot
	results, and budget/class-count controls use deterministic subsets. Deployment
	therefore requires host-specific validation of the Guard and probability map.

	\section*{Code Availability}
	The implementation is available at
	\url{https://github.com/Trex1102/ptpc-code}.

	\FloatBarrier
	\clearpage
	\raggedbottom
	{
		\small
		\setlength{\bibsep}{1pt}
		\bibliographystyle{ieeenat_fullname}
		\bibliography{main}
	}
	
\end{document}

%% file: preamble.tex
\usepackage{amsfonts}
\usepackage[accsupp]{axessibility}
\usepackage{array}
\usepackage{adjustbox}
\usepackage{multirow}
\usepackage{placeins}
\usepackage{pgfplots}
\usepackage{tikz}
\usepackage{float}

\usetikzlibrary{calc,positioning}
\usepgfplotslibrary{groupplots}
\pgfplotsset{compat=1.18}

\newcolumntype{L}[1]{>{\raggedright\arraybackslash}p{#1}}

\newcommand{\best}[1]{\textbf{#1}}
\newcommand{\second}[1]{\underline{#1}}

\newcommand{\tablefontsize}{\footnotesize}

\definecolor{pcbbase}{HTML}{5F7183}
\definecolor{pcbgain}{HTML}{147A6C}
\definecolor{pcbloss}{HTML}{C96E1A}
\definecolor{pcbfinal}{HTML}{0F4C5C}
\definecolor{pcbgrid}{HTML}{D7DEE5}
\definecolor{pcbmuted}{HTML}{657483}
\definecolor{detectorblue}{HTML}{1E5A8A}
\definecolor{detectororange}{HTML}{C76B18}
\definecolor{detectorteal}{HTML}{0F766E}

%% file: sec/variance_camera_ready.tex
\input{sec/canonical_uncertainty}

%% file: sec/canonical_uncertainty.tex
\paragraph{Paired uncertainty.}
Mean-gain intervals exclude zero for all four detector--dataset combinations
(Fig.~\ref{fig:native_ci}). Three individual-setting intervals include zero,
so the evidence is stronger for the average improvement than for every setting.
Protocols and per-setting intervals are supplementary.

\input{sec/native_ci_figure}

%% file: sec/native_ci_figure.tex
\begin{figure}[t]
\centering
\includegraphics[width=\columnwidth]{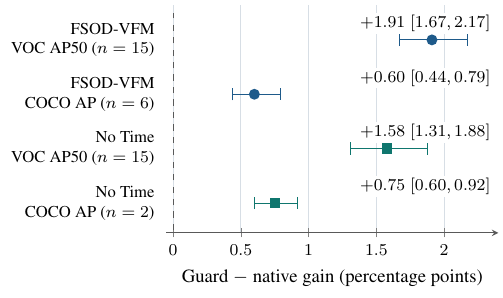}
\caption{\textbf{Paired uncertainty of the canonical continuous Guard.}
Mean gains with marginal 95\% intervals from 2,000 paired image resamples,
conditional on fixed checkpoints, supports, and source-selected parameters.
Shared image draws preserve dependence across settings; $n$ counts settings.}
\label{fig:native_ci}
\end{figure}

%% file: sec/repeated_ablations.tex
\paragraph{Repeated fine-tunes.}
The positive paired gains in Table~\ref{tab:variance_main} indicate stability
across optimizer seeds with fixed supports. These are binary-limit controls,
rather than repeats of the canonical continuous Guard.

\begin{table}[t]
	\centering
	\caption{\textbf{Repeated fine-tunes.} DeFRCN VOC 5-shot AP50 with
		binary-limit PTPC-B over five fine-tunes per split. $\Delta$ is the
		paired gain; summaries show mean\(\pm\)SD.}
	\label{tab:variance_main}
	\begingroup\footnotesize\setlength{\tabcolsep}{4pt}
	\renewcommand{\arraystretch}{.94}
	\setlength{\aboverulesep}{1pt}\setlength{\belowrulesep}{1pt}
	\begin{tabular*}{\linewidth}{@{\extracolsep{\fill}}llccc@{}}
		\toprule
		Split & Repeat & DeFRCN & $+$\,PTPC-B & Paired $\Delta$ \\
		\midrule
		\multirow{5}{*}{1}
		 & 0 & 62.14 & 75.21 & $+13.07$ \\
		 & 1 & 62.58 & 76.03 & $+13.45$ \\
		 & 2 & 61.44 & 75.13 & $+13.69$ \\
		 & 3 & 62.11 & 75.50 & $+13.38$ \\
		 & 4 & 61.86 & 75.06 & $+13.20$ \\
		\cmidrule(l){2-5}
		 & mean & $62.03_{\pm0.42}$ & $75.39_{\pm0.39}$ & $+13.36_{\pm0.24}$ \\
		\midrule
		\multirow{5}{*}{2}
		 & 0 & 50.47 & 60.22 & $+9.76$ \\
		 & 1 & 50.26 & 59.64 & $+9.39$ \\
		 & 2 & 50.07 & 59.65 & $+9.58$ \\
		 & 3 & 51.13 & 60.62 & $+9.49$ \\
		 & 4 & 50.84 & 60.32 & $+9.48$ \\
		\cmidrule(l){2-5}
		 & mean & $50.55_{\pm0.43}$ & $60.09_{\pm0.43}$ & $+9.54_{\pm0.14}$ \\
		\midrule
		\multirow{5}{*}{3}
		 & 0 & 56.87 & 67.48 & $+10.62$ \\
		 & 1 & 57.68 & 67.77 & $+10.09$ \\
		 & 2 & 57.27 & 67.43 & $+10.17$ \\
		 & 3 & 57.43 & 67.54 & $+10.11$ \\
		 & 4 & 57.66 & 67.88 & $+10.23$ \\
		\cmidrule(l){2-5}
		 & mean & $57.38_{\pm0.33}$ & $67.62_{\pm0.19}$ & $+10.24_{\pm0.22}$ \\
		\midrule
		\multicolumn{2}{@{}l}{All splits} & $56.65_{\pm0.27}$ & $67.70_{\pm0.19}$ & \best{$+11.05_{\pm0.09}$} \\
		\bottomrule
	\end{tabular*}
	\endgroup
\end{table}

\paragraph{Alternative support draws.}
Table~\ref{tab:support_draws_main} shows positive binary-limit gains across
all 120 VOC pairs, with greater variability at low shots. Four MFDC COCO
10-shot draws likewise give \(2.5\pm0.4\) AP, with all four gains positive.

\begin{table}[t]
	\centering
	\caption{\textbf{Alternative support draws.} Binary-limit PTPC-B minus
		detector AP50 over four official support draws, mean\(\pm\)SD.}
	\label{tab:support_draws_main}
	\begingroup\footnotesize\setlength{\tabcolsep}{2pt}
	\renewcommand{\arraystretch}{.94}
	\setlength{\aboverulesep}{1pt}\setlength{\belowrulesep}{1pt}
	\begin{adjustbox}{max width=\linewidth}
	\begin{tabular}{@{}llccccc@{}}
		\toprule
		& & 1-shot & 2-shot & 3-shot & 5-shot & 10-shot \\
		\midrule
		\multirow{3}{*}{DeFRCN}
		 & S1 & $+11.8_{\pm3.5}$ & $+8.9_{\pm0.6}$ & $+9.9_{\pm0.9}$ & $+9.4_{\pm0.8}$ & $+9.7_{\pm0.6}$ \\
		 & S2 & $+5.3_{\pm1.1}$ & $+7.1_{\pm1.0}$ & $+7.7_{\pm0.7}$ & $+7.7_{\pm0.5}$ & $+8.0_{\pm0.8}$ \\
		 & S3 & $+13.6_{\pm3.9}$ & $+9.9_{\pm1.1}$ & $+10.5_{\pm2.6}$ & $+9.9_{\pm1.6}$ & $+9.6_{\pm1.0}$ \\
		\midrule
		\multirow{3}{*}{MFDC}
		 & S1 & $+6.9_{\pm1.0}$ & $+5.2_{\pm0.8}$ & $+6.9_{\pm1.1}$ & $+7.4_{\pm0.9}$ & $+5.4_{\pm0.9}$ \\
		 & S2 & $+4.8_{\pm0.4}$ & $+3.4_{\pm1.6}$ & $+7.4_{\pm3.2}$ & $+6.1_{\pm1.8}$ & $+5.4_{\pm0.5}$ \\
		 & S3 & $+5.7_{\pm1.8}$ & $+4.4_{\pm1.0}$ & $+5.2_{\pm0.7}$ & $+6.3_{\pm3.0}$ & $+4.8_{\pm1.1}$ \\
		\bottomrule
	\end{tabular}
	\end{adjustbox}
	\endgroup
\end{table}